\documentclass[11pt,a4paper]{article}

\usepackage{fullpage}

\usepackage{fontspec}

\newfontfamily\devanagarifont{NotoSerifDevanagari-Regular.ttf}[
  Path=fonts/,
  Script=Devanagari,
  AutoFakeBold=1.6
]
\newfontfamily\bengalifont{NotoSerifBengali-Regular.ttf}[
  Path=fonts/,
  Script=Bengali,
  AutoFakeBold=1.6
]
\newfontfamily\kannadafont{NotoSerifKannada-Regular.ttf}[
  Path=fonts/,
  Script=Kannada,
  AutoFakeBold=1.6
]
\newfontfamily\malayalamfont{NotoSerifMalayalam.ttf}[
  Path=fonts/,
  Script=Malayalam,
  AutoFakeBold=1.6
]

\newcommand{\san}[1]{{\devanagarifont #1}}
\newcommand{\hin}[1]{{\devanagarifont #1}}
\newcommand{\mar}[1]{{\devanagarifont #1}}
\newcommand{\ben}[1]{{\bengalifont #1}}
\newcommand{\kan}[1]{{\kannadafont #1}}
\newcommand{\mal}[1]{{\malayalamfont #1}}

\newfontfamily\isofont{NotoSerif-Regular.ttf}[
  Path=fonts/,
  AutoFakeBold=1.6
]

\usepackage{booktabs}
\usepackage{tabularx}
\usepackage{array}
\usepackage{amsmath}
\usepackage{graphicx}
\usepackage{enumitem}
\usepackage{titlesec}
\usepackage{xcolor}
\usepackage{microtype}
\usepackage{hyperref}

\newcommand{\authors}{%
  Chaitali Dangarikar\textsuperscript{1},
  Arnab Bhattacharya\textsuperscript{1},
  Hrishikesh Terdalkar\textsuperscript{2},\\
  Karthika N J\textsuperscript{3},
  Pramit Bhattacharyya\textsuperscript{4},
  Ganesh Ramakrishnan\textsuperscript{3},\\
  Shubhangi Agarwal\textsuperscript{1},
  Ramamurthy S\textsuperscript{1},
  Chethana K L\textsuperscript{1},
  Annarao Kulkarni\textsuperscript{5},\\
  Srinidhi Balasubramanian\textsuperscript{1},
  Krishnapriya P S\textsuperscript{2},
  Pallabi Chowdhury\textsuperscript{1}
}

\newcommand{\affiliations}{%
  \textsuperscript{1}Indian Institute of Technology Kanpur, India\\
  \textsuperscript{2}LTRC, IIIT Hyderabad, India\\
  \textsuperscript{3}Indian Institute of Technology Bombay, India\\
  \textsuperscript{4}BITS Pilani, Hyderabad Campus, India\\
  \textsuperscript{5}CDAC, Bengaluru, India
}

\newcommand{\emails}{%
  \url{cadangarikar@gmail.com},
  \url{arnabb@iitk.ac.in},
  \url{hrishikeshrt@iiit.ac.in}\\
  \url{karthika@cse.iitb.ac.in},
  \url{pramit.bhattacharyya@hyderabad.bits-pilani.ac.in},
  \url{ganesh@cse.iitb.ac.in}
}

\newcommand{\authornames}{%
  Chaitali Dangarikar, Arnab Bhattacharya, Hrishikesh Terdalkar,
  Karthika N J et al.
}

\newcommand{\tagseturl}{https://samanvaya-tagset.github.io/}
\newcommand{\tutorialurl}{https://samanvaya-tagset.github.io/tutorial/}

\newcommand{\dependencyTagCount}{64}
\newcommand{\morphologyTagCount}{72}
\newcommand{\sentenceTagCount}{14}
\newcommand{\tokenTypeCount}{5}
\newcommand{\sentenceMeaningCount}{8}
\newcommand{\sentenceStructureCount}{3}
\newcommand{\voiceTagCount}{3}
\newcommand{\tamValueCount}{26}
\newcommand{\morphValueCount}{46}
\newcommand{\morphologyStatisticsRows}{
Tense & 6 \\
Aspect & 4 \\
Mood & 16 \\
Inflectional & 20 \\
Pragmatic & 26 \\
}

\newcommand{\defineexample}[2]{\expandafter\def\csname #1\endcsname{#2}}
\newcommand{\showexample}[1]{\csname #1\endcsname}
\providecommand{\textiso}[1]{{\isofont #1}}
\newcounter{samanvayaexample}
\newenvironment{samanvayaexample}[1]{%
  \refstepcounter{samanvayaexample}\par\medskip
  \noindent\textbf{Example \thesamanvayaexample. #1}\par\smallskip
  \begingroup\small\setlength{\tabcolsep}{3pt}%
}{\endgroup\par\medskip}
\newcommand{\depexsan}[8]{%
  \begin{samanvayaexample}{#1 \textnormal{(Sanskrit; dependency)}}
  \begin{tabularx}{\linewidth}{@{}p{.17\linewidth}X@{}}
  Sentence & \san{#2}\\
  Transliteration & \textiso{#3}\\
  Gloss & #4\\
  Translation & #5
  \end{tabularx}\par\smallskip
  \centerline{\includegraphics[width=.39\linewidth]{#8}}
  \end{samanvayaexample}}
\newcommand{\morphexsan}[8]{%
  \begin{samanvayaexample}{#1: #2 \textnormal{(Sanskrit; morphology)}}
  \begin{tabularx}{\linewidth}{@{}p{.17\linewidth}X@{}}
  Marked at & #3\\
  Sentence & \san{#4}\\
  Transliteration & \textiso{#5}\\
  Gloss & #6\\
  Translation & #7
  \end{tabularx}
  \end{samanvayaexample}}

\defineexample{karta_san_ex1}{%
  \depexsan
    {\textiso{Kartā}}
    {देवदत्तः ओदनं पचति}
    {dēvadattaḥ ōdanaṁ pacati}
    {Devadatta rice cooks}
    {Devadatta cooks rice}
    {empty.png}
    {0.33}
    {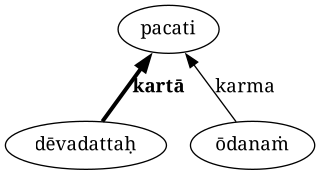}%
}

\defineexample{vartamana_san_ex1}{%
  \morphexsan
    {Tense}
    {\textiso{Vartamāna} (Present)}
    {Morphological}
    {सः \textbf{खादति}।}
    {saḥ khādati.}
    {he eats}
    {He eats.}
    {सः खादति।}%
}

\defineexample{karta_multilingual}{%
  \begin{samanvayaexample}{\textiso{Kartā} \textnormal{(Hindi, Marathi, Bengali, Kannada, Malayalam; dependency)}}
  \begin{tabularx}{\linewidth}{@{}p{.17\linewidth}p{.36\linewidth}X@{}}
  Hindi & \hin{देवदत्त चावल पकाता\_है} & \textiso{dēvadatta cāvala pakātā\_hai}\\
  Marathi & \mar{देवदत्त भात शिजवतो} & \textiso{dēvadatta bhāta śijavatō}\\
  Bengali & \ben{দেবদত্ত ভাত রান্না\_করে} & \textiso{dēbadatta bhāta rānnā\_karē}\\
  Kannada & \kan{ದೇವದತ್ತನು ಅನ್ನವನ್ನು ಬೇಯಿಸುತ್ತಾನೆ} & \textiso{dēvadattanu annavannu bēyisuttāne}\\
  Malayalam & \mal{ദേവദത്തൻ അരി വേവിക്കുന്നു} & \textiso{dēvadattan ari vēvikkunnu}\\[2pt]
  Gloss & \multicolumn{2}{l@{}}{Devadatta rice cooks}\\
  Translation & \multicolumn{2}{l@{}}{Devadatta cooks rice}
  \end{tabularx}
  \end{samanvayaexample}}

\hypersetup{
  colorlinks=true,
  urlcolor=blue!50!black,
  citecolor=blue!50!black,
  linkcolor=blue!50!black,
  pdftitle={Samanvaya: A Common Grammatical Tagset for Indian Languages},
  pdfauthor={\authornames},
  pdfsubject={Morphological and dependency annotation}
}

\titleformat{\section}{\large\bfseries}{\thesection}{.6em}{}
\titlespacing*{\section}{0pt}{8pt}{4pt}
\setlist[itemize]{leftmargin=*,nosep,topsep=2pt}
\newcommand{\tagname}[1]{\textit{#1}}

\newcommand{\comment}[1]{}

\begin{document}
\begin{center}
  {\LARGE\bfseries Samanvaya: A Common Grammatical Tagset\\[2pt]
  for Indian Languages}\par\vspace{5pt}
  {\small\authors}\par\vspace{5pt}
{\footnotesize\affiliations}\par\vspace{5pt}
{\footnotesize\emails}\par\vspace{5pt}
  \href{\tagseturl}{\textbf{\tagseturl}}
\end{center}

\begin{abstract}
  \textbf{Samanvaya} (which means ``harmony'' or ``coordination'') is a
  grammatical tagging scheme for Indian languages, which
  combines sentence-level descriptions of
  meaning, structure, and voice with word-level token types, morphology,
  and dependency relations.
  Grammatical word groups combine expressions
  whose written word boundaries differ across languages. The tagset
  contains \sentenceTagCount{} sentence-level values,
  \tokenTypeCount{} token types, \morphologyTagCount{} morphological
  values, and \dependencyTagCount{} dependency relations, with punctuation
  counted separately. Definitions and multilingual examples are available
  through the accompanying reference website.
\end{abstract}

\section{Introduction}

\textbf{Samanvaya} (which means ``harmony'' or ``coordination'' in Sanskrit and many major Indian languages) is a grammatical tagging
scheme for Indian languages, which combines sentence-level descriptions of meaning, structure, and voice with word-level token types, morphology, and dependency relations.
It covers dependency relations, word grouping, morphology
and sentence-level properties, and illustrates each of them with examples from 6 Indian languages, namely,
Sanskrit, Hindi, Marathi, Bengali, Kannada and Malayalam. These six languages
are written in four different scripts.
\emph{Samanvaya} draws upon the principles of Sanskrit grammar (Paninian framework), but is not restricted to it.
It incorporates features from other Indian language grammars.
One of the driving principles of Samanvaya is its inclusiveness.
If there is a feature in a language, it is made part of Samanvaya, even that feature is unique and absent in other languages.
The first version of Samanvaya that includes in detail only the dependency relationships was published in 2024~\cite{book}.

\comment{

The book \emph{Samanvaya: An Interlingua for Unity of Indian
Languages}~\cite{book} presents a common account of the grammatical structure
of Indian languages.
As the preface of the book puts it,

\begin{quote}\small
  ``Central to Samanvaya are dependency relations that draw upon the principles
  of Sanskrit grammar while also incorporating features from various native
  Indian languages.''~\cite{book}
\end{quote}

}

In this paper, we describe the Samanvaya tagset, i.e., the tags used for
annotation in the book, as a resource in its own right.

A central notion in Samanvaya is that of a \emph{word group}. Languages differ
in where they place word boundaries in writing. For example, the Hindi verb
\hin{पकाता है} (\textiso{pakātā hai}, `cooks') is written as two words, whereas
its Marathi counterpart \mar{शिजवतो} (\textiso{śijavatō}) is a single word.
Samanvaya treats such auxiliary chains, as well as compound predicates, as
single grammatical units wherever the analysis calls for it, irrespective of
how they are written. The dependency graph is then defined over these units.
Consequently, the units have to be decided before any relation can be
assigned (Section~\ref{sec:dependency}).

\section{Related Work}

Computational work on Indian languages has long drawn on Pāṇinian grammar,
particularly for describing the roles of participants in an action and how
these roles relate to case marking~\cite{paninian}. Samanvaya follows the same
grammatical orientation, and its dependency labels should be read in this
tradition. For instance, the \textit{kāraka} relation \tagname{kartā} is not
the same as a surface subject.

The Language Technologies Research Centre (LTRC), IIIT Hyderabad, developed
AnnCorra as a common scheme for part-of-speech (POS) and chunk annotation of
Indian languages~\cite{anncorra}. Its POS tags identify lexical categories,
while gender, number and person come from morphological analysis. Chunk tags
mark units such as noun groups and finite and non-finite verb groups. The LTRC
dependency framework uses Pāṇinian \textit{kāraka} and other relations to
represent syntactico-semantic structure, as in the Hindi/Urdu
treebank~\cite{hutb}. Samanvaya shares this separation of categories, features
and relations. The token types, the sentence-level tags and the morphological
values described in this paper are, however, specific to Samanvaya.

Universal Dependencies (UD)~\cite{ud} also keeps POS categories, morphological
features and dependency relations separate, in a scheme meant for all
languages. In addition to these, Samanvaya has tags for the meaning, structure
and voice of a sentence, and uses the token types described in
Section~\ref{sec:token}. Converting between the two schemes would require
decisions about units, the scope of features and the correspondence between
labels. We do not attempt such a mapping, or a comparative evaluation, in this
paper.

\section{Overview of the Tagset}

Samanvaya separates properties of a sentence from properties of the words in
it. At the sentence level, there are three tagsets, for the \emph{meaning},
the \emph{structure} and the \emph{voice} of a sentence, with
\sentenceMeaningCount, \sentenceStructureCount{} and \voiceTagCount{} values,
respectively. At the word level, every word or word group is tagged with its
\emph{token type}, its \emph{morphology} and its \emph{dependency relation} to
its head. There are \tokenTypeCount{} token types and \morphologyTagCount{}
morphological values. Of the latter, \tamValueCount{} are tense, aspect and
mood (TAM) values, and the remaining \morphValueCount{} are inflectional and
pragmatic values. The dependency tagset has \dependencyTagCount{} relations,
along with a separate label for punctuation. Table~\ref{tab:statistics} gives
the number of values in each tagset.

\begin{table}[!ht]
  \centering
  \small
  \begin{minipage}[t]{.40\linewidth}
    \centering
    \begin{tabular}{@{}lr@{}}
      \toprule
      Morphology & Values\\
      \midrule
      \morphologyStatisticsRows
      \midrule
      \textbf{Total} & \textbf{\morphologyTagCount}\\
      \bottomrule
    \end{tabular}
  \end{minipage}\hfill
  \begin{minipage}[t]{.57\linewidth}
    \centering
    \begin{tabular}{@{}lr@{}}
      \toprule
      Tagset & Values\\
      \midrule
      Sentence meaning & \sentenceMeaningCount\\
      Sentence structure & \sentenceStructureCount\\
      Voice & \voiceTagCount\\
      Token types & \tokenTypeCount\\
      Dependency relations & \dependencyTagCount\\
      Punctuation & 1\\
      \bottomrule
    \end{tabular}
  \end{minipage}
  \caption{Number of values in each tagset: morphology, including TAM (left),
  and the sentence-level and other word-level tagsets (right).}
  \label{tab:statistics}
\end{table}

These tags are recorded in separate fields. For a noun, for example, the token
type, the case and the relation to the verb are three different tags. This
allows the same relation to be realized through different cases, across
languages as well as across voice constructions within a language. The
numbers above describe the tagset as a whole; which categories apply to a
particular language, and how they are realized, is specific to that language.

\section{Sentence-level Tags}

\subsection{Sentence Meaning}

There are eight values for sentence meaning: declarative, interrogative,
exclamatory, imperative, optative, negative, conditional and dubitative.
Together, they capture the communicative force of a sentence, its polarity and
the kind of statement it makes. Sentence meaning is tagged separately from
verbal mood. An imperative verb form is part of the morphological analysis,
whereas an imperative sentence is part of the sentence-level analysis.

\subsection{Sentence Structure}

A sentence is tagged as simple, compound or complex. This describes how its
clauses are organized, independent of its meaning. A conditional sentence, for
instance, is tagged as conditional for its meaning, i.e., for the relation
between a condition and its consequence, and as complex for its clause
structure.

\subsection{Voice}
\label{sec:voice}

Voice is tagged at the sentence level as active, passive or impersonal
passive. It concerns the predicate and the arrangement of participants and
their case marking. In a passive sentence, the case marking changes, but the
participant keeps its \tagname{kartā} relation. For example, Devadatta is the
\tagname{kartā} both in the active Sanskrit sentence \san{देवदत्तः ओदनं पचति}
(\textiso{dēvadattaḥ ōdanaṁ pacati}, `Devadatta cooks rice') and in its passive
counterpart \san{देवदत्तेन ओदनं पच्यते} (\textiso{dēvadattēna ōdanaṁ
pacyatē}, `rice is being cooked by Devadatta'). For this reason, voice and dependency
relations are tagged separately.

\section{Token Types}
\label{sec:token}

There are five token types:
\begin{description}[style=nextline,leftmargin=1.5em,labelindent=0pt,labelsep=.5em]
  \item[\san{नामवत्} (nominal/indeclinable)] Nominal and indeclinable forms.
  \item[\san{क्रियावत्} (non-finite verb-derived)] Verb-derived forms that
  function as nominal or adjectival units.
  \item[\san{क्रियापद} (finite verb)] Forms inflected for TAM and agreement
  that function as predicates.
  \item[\san{संयोगमूलक क्रिया} (compound predicate)] A noun or adjective
  combined with a light verb to form a predicate.
  \item[\san{विदेशी} (foreign token)] A token of non-native origin occurring
  in its original script or adapted to the script of the text.
\end{description}
The token type decides which further tags apply to a unit. Nominal forms get
case, number and gender values, as applicable, whereas finite verbs get TAM
and agreement values. Foreign tokens and compound predicates need some further
decisions, which we discuss in Section~\ref{sec:scope}.

\section{Morphology}

\subsection{Tense, Aspect and Mood}

Morphology has six tense, four aspect and sixteen mood values. The tense
values are simple future, distant future, present, non-witnessed past,
distant past and simple past. The aspect values are continuous (progressive),
simple perfective, perfect and habitual. The mood values are indicative,
imperative, conditional, counter-factual, contra-expectation, subjunctive,
desire, benediction, obligation, ability, possibility, dubitative,
satisfactive, warning, hortative and reportative.

Tense, aspect and mood are tagged independently of each other, even when a
single form expresses more than one of them. The evidence for a value may come
from inflection, from an auxiliary or from a particle. Which of these
distinctions a language actually makes, and how, has to be established for
each language separately.

\subsection{Inflectional Features}

The inflectional features are person, number, case and gender. Person has five
values: first person, third person, and three second-person values for
informal, ordinary and respectful address. Number is singular, dual or plural.
Case has eight values, namely, the seven numbered cases (\textit{vibhakti})
and the vocative. Gender is masculine, feminine, neuter or common.

The numbered cases apply to nominal forms. Case is evidence for the dependency
analysis, but assigning a relation also requires the context of the sentence.
Similarly, the forms to which number and gender apply have to be described for
each language.

\subsection{Pragmatic Features}

The pragmatic features are negation, honorificity, inclusivity, emphasis,
interrogation, confirmation, evidentiality (reportative meaning), conjunction,
humbleness, classifiers, specification and comparison. Negation has three
values: absent, present and double negation. Inclusivity distinguishes
exclusive and inclusive reference, along with an unmarked (not applicable)
value. The remaining features are simply marked as present or absent.

These features may be marked inflectionally or lexically. Honorificity, for
example, may interact with person or number, whereas emphasis or reportative
meaning may be marked by a particle.

\subsection{Morphological Tagging}

A morphological tag specifies a category, its value and the level at which it
is realized, i.e., within a word or in a word group. In Example~1, the
Sanskrit verb \san{खादति} (\textiso{khādati}, `eats') is tagged with the
present tense value \tagname{vartamāna}.
\showexample{vartamana_san_ex1}
\noindent
Here, tense is realized morphologically, within the verb form itself. Person
and number are tagged separately, even though the same inflected form
expresses them. In another language, a comparable tense distinction may be
realized through an auxiliary or a larger construction, as with the Hindi
\hin{पकाता है} in Example~3.

\section{Dependency Relations}
\label{sec:dependency}

The dependency relations fall into a number of families: \textit{kāraka}
relations, non-\textit{kāraka} relations, and relations for modification,
interrogation, coordination, negation, purpose, comparison, clauses and verbs.
Among other things, they distinguish causative and mediating participants,
spatial and temporal relations, reduplication, quoted speech, complement
clauses and relations between actions. Punctuation has a label of its own.

A dependency is a triple $\langle d,r,h\rangle$, where the dependent $d$ is
related to the head $h$ by the relation $r$. Example~2, taken from the book,
shows the relations \tagname{kartā} and \tagname{karma} in a simple
transitive sentence.
\showexample{karta_san_ex1}
\noindent
Here, \san{देवदत्तः} is the \tagname{kartā} and \san{ओदनं} is the
\tagname{karma} of the root verb \san{पचति}. Since the relation is a
syntactico-semantic role and not a case, the same analysis holds in the
passive, where the case marking is different (Section~\ref{sec:voice}).

Example~3 gives the same sentence in the other five languages, also from the
book. All five have the same dependency graph as Example~2, but the verb is
written differently. In Marathi, Kannada and Malayalam, it is a single word.
In Hindi, \hin{पकाता है} (\textiso{pakātā hai}) consists of a participle and
an auxiliary, and in Bengali, \ben{রান্না করে} (\textiso{rānnā karē})
combines the noun \ben{রান্না} (`cooking') with the light verb \ben{করা}
(`to do'), i.e., it is a compound predicate. Samanvaya treats each of these as
a single unit, shown joined by an underscore, and the relations attach to the
unit as a whole. Without word grouping, the Hindi and Bengali graphs would
contain an extra node with no counterpart in the other languages.
\showexample{karta_multilingual}
\noindent
Thus, the case of a noun, its relation to the head and the voice of the
sentence are recorded in three separate fields. This lets us compare a
relation and its formal realization independently, both within a language
and across languages.

\section{Open Issues}
\label{sec:scope}

Some annotation decisions are not settled by the tagset itself and have to be
addressed by annotation guidelines. First, a sentence may have more than one
meaning tag; a declarative sentence may also be negative or conditional. The
guidelines need to specify which combinations are allowed and whether one
label takes precedence over another. Second, the token types are defined on
the basis of grammatical function, predicate composition and lexical origin,
and these criteria can overlap. A foreign token, for instance, may function as
a noun or as a verb. The guidelines need to specify how the token type is to
be assigned in such cases.

Further, this paper only describes the tagset and illustrates it with a few
analyses. Measuring inter-annotator agreement, parsing performance,
consistency across languages and coverage of ambiguous constructions requires
annotation studies, which we leave for future work. Likewise, a
correspondence with AnnCorra, UD or other schemes requires an explicit mapping
of units and labels.

\section{Availability}

The tag definitions and different examples in multiple languages can be found in
\expandafter \url \expandafter{\tagseturl}. The
\href{\tutorialurl}{tutorial}~\cite{tutorial} and the book~\cite{book} discuss
the annotation scheme in more detail.

\bibliographystyle{apalike}
\begingroup
\small
\bibliography{references}
\endgroup
\end{document}